\documentclass[11pt]{article}
\usepackage{elasticreport}

\renewcommand{\ReportTitle}{DexLaWAM: Geometry-Grounded Latent World Action Model for Dexterous Manipulation}
\renewcommand{\ReportShortTitle}{Dexterous manipulation}
\renewcommand{\ReportAuthors}{Yuheng Zhao$^{1,2}$ \quad Jianshu Hu$^{1}$ \quad Zhiyuan Guan$^{1,2}$ \quad Shujia Li$^{1,2}$ \quad Yutong Ban$^{1,2}$}
\renewcommand{\ReportAffiliations}{$^1$Elastic Robotics\quad $^2$Shanghai Jiao Tong University}
\renewcommand{\ReportContact}{Correspondence: \texttt{yban@sjtu.edu.cn}}
\renewcommand{\ReportLinks}{\href{https://DexLaWAM.github.io/}{Project page}\quad /\quad\href{https://github.com/jiduster/DexLaWAM}{Code}\quad /\quad\href{https://huggingface.co/jiduster/DexLaWAM}{Model Weights}}
\renewcommand{\ReportKeywords}{Dexterous Manipulation; World Action Models; Latent World Models}
\hypersetup{pdftitle={Elastic Robotics: Technical Report Template},pdfauthor={Elastic Robotics}}

\begin{document}
\MakeReportTitle
\begin{reportabstract}
Latent world models have manifested great potential in enhancing policies' performance on various kinds of gripper-based manipulation tasks with world dynamic priors gained through pretraining over colossal egocentric data, but extending their success to dexterous manipulation tasks remains challenging because the coarse-grained nature of latent feature representations makes it difficult to fully model the fine details of interactions between dexterous hands and objects.
To better incorporate object-awareness into action generation, we introduce DexLaWAM, a geometry-supervised latent world-action framework for language-conditioned bimanual dexterous manipulation.
Building on a pretrained latent action model, the policy predicts future visual features from the current observation and instruction.
A joint interaction encoder aggregates the predicted future features into compact tokens via learnable queries, which are then applied to the action expert.
During policy training, future object poses and their relation with end-effectors are used as supervision for grounding the generation of tokens with geometric knowledge.
Conditioned on the combination of generated visual tokens, predicted world states, and semantics from VLM, an object-aware action expert would be able to generate action chunks without explicit object pose inputs at inference time.
On the bimanual tasks of DexJoCo, DexLaWAM reaches 42.7$\%$ in terms of overall task performance, significantly surpassing $\pi_{0.5}$, GR00T-N1.5, and LaWAM.
\end{reportabstract}

\section{Introduction}
\label{sec:intro}

Bimanual dexterous manipulation asks a policy to anticipate object motion while coordinating two high-DoF hands.
In the realm of gripper-based manipulations, approaches based on imitation learning have been profoundly established. Language-conditioned vision-language-action policies offer an imitation interface for this setting~\citep{brohan2023rt2,kim2024openvla,black2024pi0}. Building upon the success of VLA models, latent world action models further add a compact predictive prior learned from egocentric observations~\citep{wang2026wamsurvey,chen2026lawam}. 
Conditioning action generation on predicted future visual features has improved gripper-based manipulation.
Dexterous manipulations, however, depend on rich spatial details that a coarse feature grid leaves unspecified: where each object will be, how an articulated part will move, and how the object sits relative to both hands.
Feeding object poses as observations would directly expose that geometry to the model, but it would bind deployment to real-time pose estimation at the same time.
Moreover, the varying number of objects in each task also poses challenges on input interface design, which hinders the generalization of the policies.

\begin{center}
  \includegraphics[width=\textwidth]{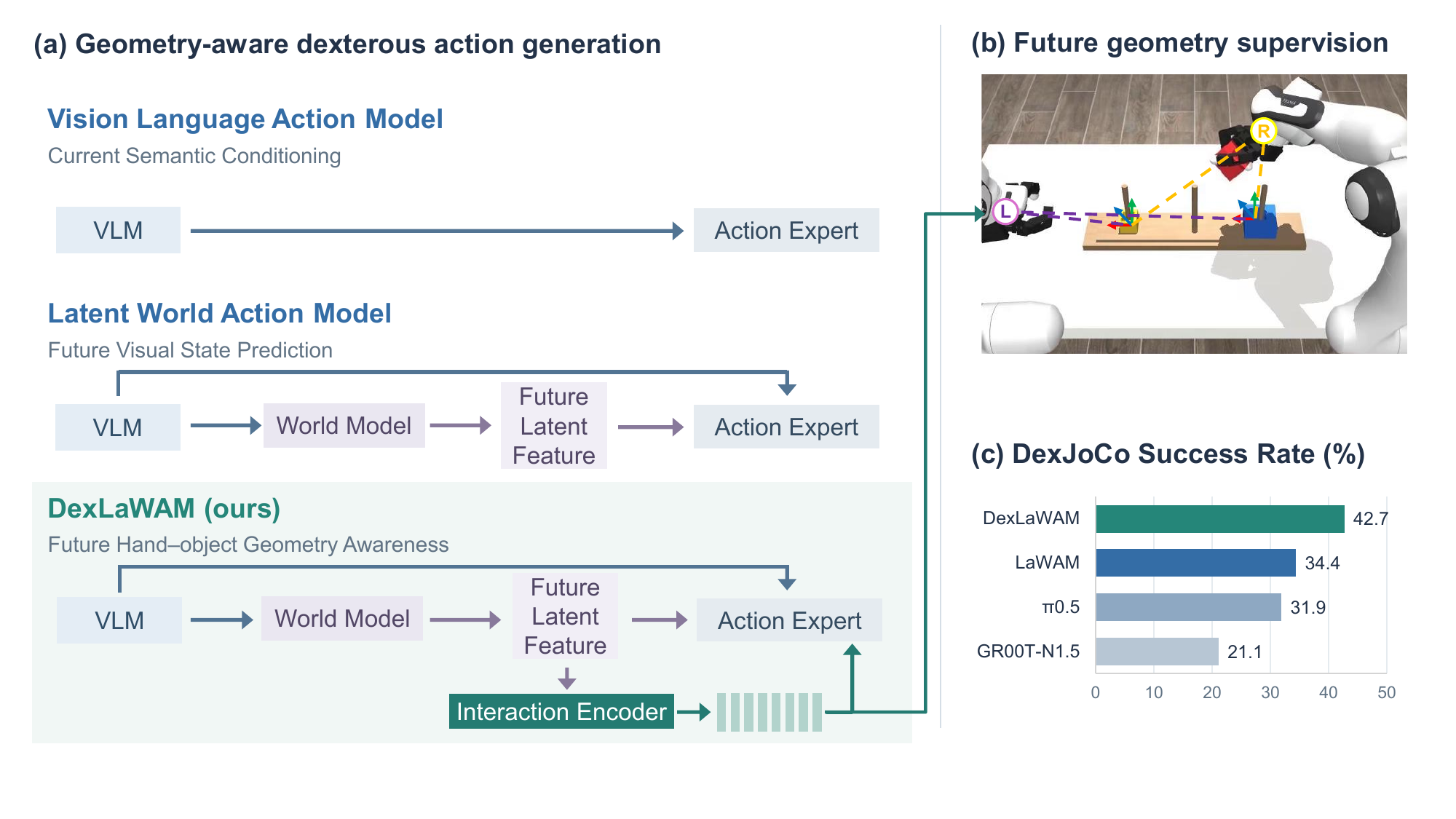}\par
  \captionsetup{hypcap=false}
  \captionof{figure}{\textbf{Dexterous action generation and spatial awareness.}
  (a) Visual Language Action models condition action generation solely on semantic features; latent world action models refine action generation with future latent state predicted by the world model, providing the robot with visual dynamic priors. Our method, DexLaWAM, further enhances visual dynamic priors with awareness of hand-object geometry and enables spatial-aware world modeling for better action generation.
  (b) Geometry awareness is developed using supervision signals composed of object pose, hand-object relations, and other optional entity features.
  (c) Average success rates on five bimanual manipulation tasks in DexJoCo under rand-obj.}
  \captionsetup{hypcap=true}
  \label{fig:teaser-draft}
\end{center}

\begin{figure*}[t]
  \centering
  \includegraphics[width=\textwidth]{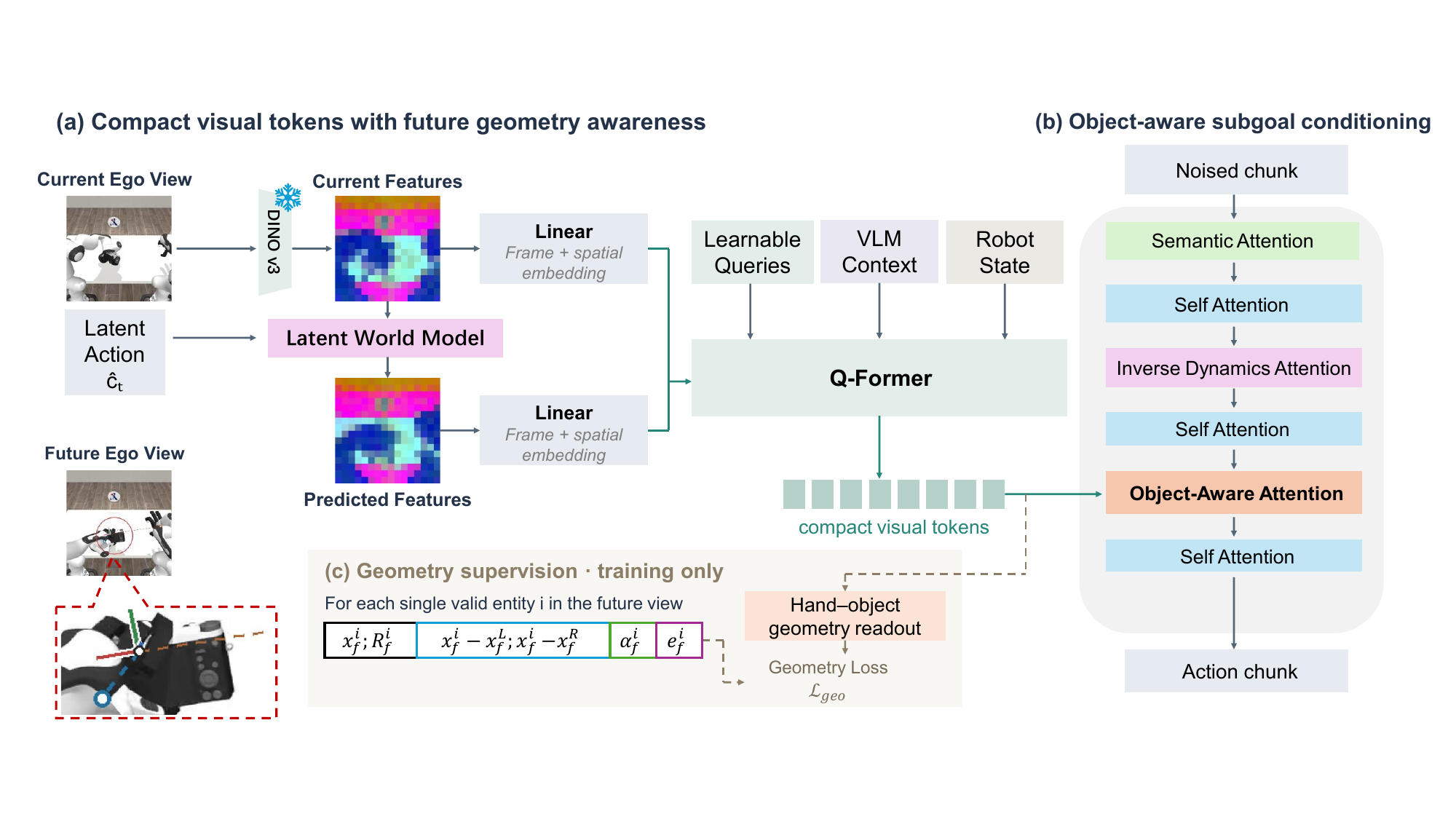}
  \caption{\textbf{Overview of DexLaWAM.}
  \textbf{(a)} Current egocentric observation $I_t$ is converted into latent world state $z_t$ with frozen DINO encoders.
  The latent world model predicts the future world state $\hat{z}_{t+\Delta}$ conditioning on a latent action $\hat{c}_t$ generated by VLM.
  $z_t$ and $\hat{z}_{t+\Delta}$ are then processed through separate projections and embeddings, and stacked together.
  Learnable tokens are conditioned by projected vision-language context and robot state, and then aggregate the stacked patches through a Q-Former, producing a set of compact visual tokens. 
  Future object pose and hand-object relations (shown as dashed lines in $I_{t+\Delta}$) are used to supervise the generation of these compact visual tokens via geometry readout heads, as shown in \textbf{(c)}.
  \textbf{(b)} These geometry-aware visual tokens are then directly injected through cross-attention and update action hidden states through a residual connection, while retaining the original semantic conditioning from VLM and dense visual conditioning from the world model.
  }
  \label{fig:method-pipeline}
\end{figure*}

To address these issues, we present DexLaWAM, a geometry-supervised latent world-action model for language-conditioned bimanual dexterous manipulation.
Our method inherits the latent world model design and direct conditioning of generated subgoals from the latent world action model design.
But instead of injecting raw object pose into the action expert, we take a more implicit approach.
Inspired by recent practices of distilling depth and world dynamics priors via trainable queries~\citep{sun2026vlajepa,wu2026pragmatic,lingbotvla2}, we use the current latent state and predicted latent state to provide a certain sense of inverse dynamics, and use a 2-block Q-Former to extract the hand-object geometry out of the original dense visual features via a set of learned queries~\citep{li2023blip}.
A joint interaction encoder reads the current and predicted grids with learned queries, conditioned on the vision-language context and the robot state, and compresses them into a fixed set of compact tokens.
During training, a readout of these tokens is supervised by the future object pose, articulation, extent, and object-to-both-hand displacements at the same prediction endpoint.
The action expert keeps its original visual, language, and dense feature conditioning, and additionally attends to the compact tokens.
The prediction loss of future geometry and action jointly supervises the generation of these compact tokens.
Meanwhile, since the interface of the action expert takes in compact visual tokens with a fixed shape, the training would not be affected by the varying number of interacted entities in different scenes.
As is depicted in Figure~\ref{fig:teaser-draft}, the inference procedure stays the same: action chunk is generated with implicit knowledge about the geometry of a future interaction, and inference still runs from RGB, proprioception, and language instructions.
Deployment therefore requires no object-pose annotations, external goal images, or online trajectory search.
Figure~\ref{fig:method-pipeline} shows the pathway.

For evaluating our method, we train single-task policies for the five bimanual DexJoCo tasks~\citep{wang2026dexjoco}: Microwave Cook, Photograph, Hanoi, Assembly, and Unlock iPad.
DexLaWAM reaches a task-average success rate of 42.7\%, against 34.4\% for LaWAM, 31.9\% for $\pi_{0.5}$~\citep{intelligence2025pi}, and 21.1\% for GR00T-N1.5~\citep{nvidia_groot_n15} (Tab.~\ref{tab:dexjoco-results}).
The gains over LaWAM are concentrated on Microwave Cook (+17.2), Photograph (+15.3), and Hanoi (+7.8).
Assembly remains comparable to LaWAM, and Unlock iPad improves only slightly; both stay difficult for every method we compare.
Ablations of the five-task average show that geometry supervision, injection of the compact tokens, and the inherited dense world-model features each contribute (Tab.~\ref{tab:ablation-results}).
In summary, this paper makes three contributions:
\begin{itemize}
\item We propose DexLaWAM, a geometry-grounded latent world action model for bimanual dexterous manipulations that applies a compact interaction representation to aggregate current and predicted future visual features for better action generation.
\item We introduce a paradigm of incorporating object-hand geometry to latent world action models via learnable queries during training, leaving inference free of additional object pose inputs.
\item We show that our method achieves the highest overall performance across the bimanual manipulation tasks in DexJoCo.
\end{itemize}

\section{Related Work}
\label{sec:related}

\paragraph{Vision-Language-Action Policies.}
RT-2 and OpenVLA transfer pretrained vision-language representations to robot action prediction~\citep{brohan2023rt2,kim2024openvla}, while $\pi_0$ uses flow matching~\citep{lipman2022flow} to generate continuous action chunks~\citep{black2024pi0}.
There has also been predictive conditioning in VLA: GR-1 jointly predicts future observations and actions~\citep{wu2023gr1}.
For incorporating spatial awareness, the Lingbot-VLA series~\citep{wu2026pragmatic,lingbotvla2} incorporates priors for depth and future visual features from vision foundation models~\citep{tan2026masked,simeoni2025dinov3} into VLM backbones via learnable queries.
We share the language-conditioned imitation-learning interface of these policies and study how predictive information is exposed to the action expert; our focus is not foresight alone, but an explicit training target for future object poses and object-hand relationships.

\paragraph{Dexterous Vision-Language-Action Models.}
Dexterous VLA research addresses both hand-specific action representations and the perception of hand-object interactions.
DexGraspVLA combines a high-level vision-language planner with a diffusion-based controller for language-guided dexterous grasping~\citep{zhong2025dexgraspvla}, creating a dual-system paradigm; XL-VLA learns a shared latent action space via aligning ways of contact across different dexterous hands~\citep{jiang2026cross}.
These works motivate adapting universal hand representations to different dexterous embodiments or crafting a hierarchical system, while our focus is the predictive spatial awareness supplied to the action expert within a system 1.

More recent works in this area introduce tactile sensing as a new input modality.
DeCAL uses contact-aware visuo-tactile fusion and joint prediction of future visual and tactile representations~\citep{fu2026decal}. 
DexTacWAM incorporates multi-finger tactile representations into a video diffusion world model to model visual and tactile evolution jointly~\citep{yuan2026dextacwam}.
We share their motivation to make interaction-relevant predictions useful for dexterous control, but our input modalities stay aligned with conventional VLA models.

\paragraph{Geometry-Aware Vision-Language-Action Models.}
Geometry can enter a policy through its observation representation or through explicit prediction targets.
SpatialVLA adds depth-derived 3D positional encodings~\citep{qu2025spatialvla}, and GeoVLA supplies point-cloud features to its action expert~\citep{sun2025geovla}.
While explicitly conditioning VLA models is indeed the most straightforward way of supplying geometric information, such conditioning also introduces requirements for extra modalities at inference time.
Our method works on the same modality as conventional VLA models, which is easier when it comes to deployment. 
These designs enrich the observed scene representation; we retain the inherited visual features and add supervision of future object configurations and their relationships to both hands.
GeoPredict applies robot-keypoint trajectory prediction and 3D-Gaussian depth rendering to supervise predictive queries that also inform action generation~\citep{qian2025geopredict}.
We share the use of auxiliary predictive supervision, but our target is specified entity-level object geometry, which is far more lightweight than multi-step robot trajectories and rendering the entire workspace depth.

\paragraph{Video-based World Action Models.}
Video-based world action models stem from the dynamics priors manifested by video diffusion models, and connect visual prediction with action control through generative representations of scene evolution~\citep{wang2026wamsurvey}.
UniPi and Lingbot-VA series generate language-conditioned video plans and convert predicted transitions into actions through inverse dynamics~\citep{du2023unipi,lingbot-va2026,zhang2026native}; DreamZero and Motus jointly generate video and actions using a pretrained video diffusion backbone~\citep{ye2026dreamzero,bi2025motusunifiedlatentaction}; Based on previous works, FastWAM proposes a model-level acceleration schema, which skips video generation at inference time~\citep{yuan2026fast}.
Our method shares the predictive conditioning but operates on visual features without synthesizing future video; Instead, we apply a more lightweight implementation and further enhance the world modeling with future geometry prediction.

\paragraph{Predictive Latent Representations for Action Generation.}
Latent world models represent world states in latent feature spaces~\citep{maes2026leworldmodel,goswami2025dexwm,zhang2026hierarchical}, which enables the model to focus on the essence of genuine dynamics while being much more lightweight compared with their counterparts operating on pixel space~\citep{wang2026wamsurvey}. 
VLA-JEPA learns continuous latent action tokens from current observations and language by conditioning a causal world predictor to match future features from a frozen V-JEPA~2 encoder~\citep{assran2025vjepa2}, which would then transfer this predictive knowledge to the VLM backbone via learnable latent action tokens and auxiliary prediction supervision from the latent world model~\citep{sun2026vlajepa}.
Similarly, LaWAM first pretrains an inverse dynamic model for generating latent actions and further integrates world dynamics prior into VLA pipelines by explicitly conditioning the action generation process on DINO~\citep{simeoni2025dinov3} features predicted by the world model~\citep{chen2026lawam}.
While latent world action models indeed achieve great performance gains in gripper-based manipulation tasks, little has been observed in the realm of dexterous manipulation where interaction with objects becomes more delicate and harder to be depicted by highly abstracted latent features.
Our work builds upon the future prediction capability of the previous latent world action model and further enhances hand-object geometry awareness, empowering better spatial understanding of latent world action models.

\clearpage
\section{Method}
\label{sec:method}

Our method augments a latent-predictive VLA with geometry-supervised interaction tokens for bimanual dexterous manipulation.
Building on the latent world-action interface of LaWAM~\cite{chen2026lawam}, we jointly encode current and predicted future visual features into a compact representation that the action expert reads through additional cross-attention.
Future object geometry and object--hand relationships supervise this representation during policy learning.
The design connects predictive visual context with spatial relationships relevant to coordinated control, while retaining a demonstration-trained action-generation interface.

\subsection{Problem Formulation}
\label{sec:problem}

We consider language-conditioned bimanual dexterous manipulation.
At time $t$, the robot observes $o_t=(I_t,q_t)$, where $I_t$ denotes RGB observations and $q_t$ is its proprioceptive state, and receives a task instruction $\ell$.
Given demonstration data $\mathcal D$, we learn a policy that produces an action chunk $A_t=(a_t,\ldots, a_{t+H-1})$ jointly controlling both arms and hands.
Following LaWAM~\cite{chen2026lawam}, we introduce a future visual representation $z_{t+\Delta}=E(I_{t+\Delta})$ and factor the predictive policy as
\begin{equation}
\begin{aligned}
 &p(A_t,z_{t+\Delta}\mid o_t,\ell)\\
 &\quad=p_\psi(z_{t+\Delta}\mid o_t,\ell)\\
 &\qquad\cdot p_\theta(A_t\mid o_t,\ell,z_{t+\Delta}),
\end{aligned}
\label{eq:latent-interface}
\end{equation}
where $E$ is a visual encoder and $\Delta$ is a prediction offset, distinct from the action horizon $H$.
The implementation uses a predicted feature $\hat z_{t+\Delta}$ as the internal visual subgoal.

Executing this subgoal requires coordinated changes in hand--object relationships: one hand may stabilize an object while the other aligns, reorients, or articulates it, and it is hard, in most cases impossible, for the abstracted latent world state to convey all the hand-object related knowledge to the action generation module. 
We therefore introduce an extra interaction representation $r_t$ to help the action expert develop action chunks with better information
\begin{equation}
\begin{aligned}
 r_t &= R_\phi\!\left(z_t,\hat z_{t+\Delta},V_t,q_t\right),\\
 A_t &\sim p_\theta\!\left(\cdot\mid o_t,\ell,\hat z_{t+\Delta},r_t\right),
\end{aligned}
\label{eq:geometry-policy}
\end{equation}
where $z_t=E(I_t)$ is the latent feature for current egocentric view image and $V_t=V(I_t,\ell)$ is the VLM embedding for current vision-language context.
To further ground $r_t$ onto hand-object geometry, a readout of $r_t$ predicts future geometry annotations $g_{t+\Delta}=\Gamma(\mathcal X_{t+\Delta},q_{t+\Delta})$ during training, where $\mathcal X_{t+\Delta}$ describes relevant entities at the prediction endpoint.
These targets specify future object configuration and spatial relationships to both hands at the same time.
This prediction objective enforces the policy's predictive representation to preserve the geometry of demonstrated interaction outcomes rather than solely matching visual features, and the knowledge about future hand-object geometry is retained via a set of learnable queries. 
By the time of deployment, the model would compute $r_t$ entirely from current inputs and model predictions.

\subsection{Compact Representation for Hand-Object Awareness}
\label{sec:joint-representation}
Following the design of LaWAM, we retain the pretrained latent action model and forward decoder of the latent world model~\cite{chen2026lawam}.
The latent action model extracts a transition code from observed frame pairs during pretraining; its decoder reconstructs future visual features from the current features and this code.
For policy learning, a latent-action head $P_\psi$ predicts the code from the current egocentric vision-language context, and the forward decoder $F$ produces
\begin{equation}
 \hat c_t=P_\psi(V_t), \qquad
 \hat z_{t+\Delta}=F(z_t,\hat c_t).
 \label{eq:latent-prediction}
\end{equation}
The resulting feature grid serves as an internally predicted subgoal.
It is available from current observations and language at deployment; the observed future frame is used only to form training targets.
The latent-action and future-feature objectives are retained when training the policy, as detailed in Sec.~\ref{sec:training}.
Inspired by inverse dynamics, we jointly applied the current latent world state and future latent world state to generate the representation $r_t$.
Let $z_t,\hat z_{t+\Delta}\in\mathbb R^{P\times d_v}$ be the observed and predicted patch grids.
We map the two latent feature grids into a shared token space using separate linear projections $W_c$ and $W_f$.
Each patch receives a shared embedding $s(p_i)$ of its normalized two-dimensional image-grid coordinate $p_i$, together with a learned current/future frame embedding $e_c$ or $e_f$:
\begin{equation}
\begin{aligned}
 C_{t,i}^{c}&=W_c z_{t,i}+s(p_i)+e_c,\\
 C_{t,i}^{f}&=W_f\hat z_{t+\Delta,i}+s(p_i)+e_f,\\
 C_t&=[C_t^c;C_t^f].
\end{aligned}
\label{eq:joint-context}
\end{equation}
Concatenation is along the patch dimension.
Spatial embeddings identify image locations, while frame embeddings distinguish observed evidence from model predictions.
They do not impose explicit point correspondences across the two frames.

A set of $K$ learned queries reads this joint context.
To condition their extraction on the task and robot configuration, we initialize them as
\begin{equation}
\begin{aligned}
 b_t&=W_v\operatorname{Pool}_{\nu_t}(V_t)
      +W_q[q_t\odot\eta_t;\eta_t],\\
 Q_t^{(0)}&=Q_{\mathrm{learn}}+\mathbf 1_K b_t^\top,
\end{aligned}
\label{eq:query-conditioning}
\end{equation}
where $\operatorname{Pool}_{\nu_t}$ averages valid vision-language tokens under attention mask $\nu_t$, and $\eta_t$ masks valid state dimensions.
The pooled context includes visual and language information.
Each query block applies residual cross-attention to $C_t$, residual self-attention among the queries, and a feed-forward network, using pre-layer normalization.
After $L$ blocks, layer normalization yields $r_t\in\mathbb R^{K\times d}$.
Our implementation uses $K=8$, $d=128$, and $L=2$ with eight attention heads.
This joint-frame extraction method gives the queries access to both current visual evidence and anticipated scene after action execution within the same attention operation, ensuring the resulting tokens inherit world model's knowledge about world evolution.

\subsection{Geometry Supervision and Action Conditioning}
\label{sec:geometry-conditioning}
Instead of explicitly providing object poses to the action expert, we take a relatively indirect approach to ground the generated visual tokens on object geometry so that the number of interacted entities in the scene would not influence the length of injected tokens.
To equip the compact visual tokens with hand-object geometry awareness, we construct a set of object-related supervisions during training by enforcing the generated visual tokens to predict future geometry. 
\paragraph{Future geometry targets.}
For the simplicity of notations, let $f=t+\Delta$ be the endpoint of the visual prediction.
For each relevant object or articulated entity $i$, we use the descriptor
\begin{equation}
\begin{aligned}
 g_f^i=\big[&x_f^i;\rho(R_f^i);x_f^i-x_f^{L};\\
            &x_f^i-x_f^{R};\alpha_f^i;e_f^i\big],
\end{aligned}
 \label{eq:geometry-descriptor}
\end{equation}
where $x_f^i$ and $R_f^i$ are the entity's world-frame position and rotation, $\rho$ concatenates the first two rotation columns, $\alpha_f^i$ is an articulation coordinate where applicable, and $e_f^i$ is an extent descriptor.
The reference positions $x_f^L,x_f^R$ stand for the positions of left and right arm flanges that support the hands.
The resulting 17-dimensional target has a per-component validity mask $m_f^i$ for unavailable or inapplicable entries.
Separate learned entity queries $U\in\mathbb R^{N\times d}$ attend to the shared interaction tokens, followed by a linear readout:
\begin{equation}
 \hat{\tilde g}_{f}=W_g\operatorname{Attn}(U,r_t,r_t).
 \label{eq:geometry-readout}
\end{equation}
The linear readout layer maps the output to standardized targets $\tilde g_{f,j}^i=(g_{f,j}^i-\mu_j)/\sigma_j$, using fixed feature-wise statistics computed from valid annotations in the training split.
We then apply masked Smooth~L1 regression:
\begin{equation}
 \mathcal L_{\mathrm{geo}}=
 \frac{\sum_{b,i,j}m_{b,j}^i\,
 \operatorname{SL1}(\hat{\tilde g}_{b,j}^i-\tilde g_{b,j}^i)}
 {\max\!\left(1,\sum_{b,i,j}m_{b,j}^i\right)},
 \label{eq:geometry-supervision}
\end{equation}
where $b$ indexes training samples, each target and mask refers to its future endpoint, and $\operatorname{SL1}$ has a unit transition threshold.
Geometry targets align with the last sampled frame used by the world model.
If that frame lies beyond an episode and is padded, its geometry entries are all masked; it contributes no geometry loss while valid action entries remain supervised.
The targets supervise object configuration and relationships to both hands rather than a physical contact model.

\paragraph{Action-expert interface.}
We retain the action expert's original semantic attention conditioning on vision-language context and robot state, and inverse dynamics attention conditioning on dense current-future visual feature pair.
After each transformer block, an independent residual cross-attention adapter additionally reads $r_t$.
Writing $h$ for the block's hidden sequence, the update is
\begin{equation}
\begin{aligned}
 Q_h&=W_h\operatorname{LN}(h),\qquad \bar r_t=\operatorname{LN}(r_t),\\
 h&\leftarrow h+W_o\operatorname{Attn}(Q_h,\bar r_t,\bar r_t).
\end{aligned}
\label{eq:interaction-adapter}
\end{equation}
The attention queries originate from the action expert, and the keys and values from the interaction representation.
Consequently, the geometry loss shapes the same compact representation that participates in action generation.

\subsection{Training and Inference}
\label{sec:training}

We train the policy from demonstration action chunks, retaining the inherited latent-prediction objectives and adding geometry supervision.
For flow matching, let $\epsilon\sim\mathcal N(0,I)$ be action noise and $\tau\in[0,1]$ the flow time.
The interpolated input is $A_t^\tau=(1-\tau)\epsilon+\tau A_t$, with velocity target $A_t-\epsilon$.
The conditional action expert $v_\theta$ minimizes
\begin{equation}
 \mathcal L_{\mathrm{act}}=
 \mathbb E_{\mathcal D,\epsilon,\tau}
 \left[\left\|v_\theta(A_t^\tau,\tau;\mathcal C_t)
 -(A_t-\epsilon)\right\|_{M}^{2}\right],
 \label{eq:action-loss}
\end{equation}
where $\mathcal C_t=(V_t,q_t,z_t,\hat z_{t+\Delta},r_t)$ collects the conditioning signals and $\|\cdot\|_M^2$ denotes mean squared error over valid action entries.

The teacher inverse dynamic model supplies a transition code $c_t^\star$ from the observed training transition for supervision, with no gradient through the teacher.
We retain future-feature reconstruction and latent-code distillation:
\begin{equation}
\begin{aligned}
 \mathcal L_{\mathrm{vis}}
 &=\mathbb E_{\mathcal D}\operatorname{MSE}
       (\hat z_{t+\Delta},z_{t+\Delta}),\\
 \mathcal L_{\mathrm{lat}}
 &=\mathbb E_{\mathcal D}\operatorname{MSE}
       (\hat c_t,\operatorname{sg}(c_t^\star)).
\end{aligned}
\label{eq:prediction-losses}
\end{equation}
Here $\operatorname{sg}$ denotes stop-gradient.
The policy objective is
\begin{equation}
 \mathcal L=\mathcal L_{\mathrm{act}}
 +\lambda_{\mathrm{vis}}\mathcal L_{\mathrm{vis}}
 +\lambda_{\mathrm{lat}}\mathcal L_{\mathrm{lat}}
 +\lambda_{\mathrm{geo}}\mathcal L_{\mathrm{geo}}.
 \label{eq:total-loss}
\end{equation}
In the pathway towards interaction token generation, $\hat z_{t+\Delta}$ remains differentiable, allowing geometry losses to backpropagate through token extraction into the predictive pathway.
The inherited direct future-feature input to the action expert retains its stop-gradient.
Future observations supervise feature and latent targets, while time-aligned future geometry supervises the auxiliary readout of $r_t$.
They are not inputs to the interaction encoder or action expert.

At inference, the world model first predicts dense visual subgoal $\hat{z}_{t+\Delta}$ with the current visual-language condition; $r_t$ is then extracted from this $\hat{z}_{t+\Delta}$ via learned queries.
The diffusion transformers then conduct flow-matching using predicted $r_t$ and $\hat{z}_{t+\Delta}$ via object-aware attention and inverse dynamics attention, respectively.
The auxiliary geometry readout is unnecessary for action generation, but could serve as a visualization tool for observing the hand-object-geometry subgoal.

\clearpage
\section{Experiments}
\label{sec:experiments}
\newcommand{\expfill}[1]{\textcolor{cvprblue}{\textbf{[Fill: #1]}}}
\newcommand{\expresult}{\textcolor{cvprblue}{\textemdash}}

We evaluate our method along three different aspects: \textbf{(1) Performance:} whether our model indeed improves the task success over bimanual manipulation tasks; \textbf{(2) Ablation: } whether the design choices of our model really contribute to the performance gain; \textbf{(3) Robustness:} whether the model could withstand the cases where no direct information about object poses is accessible.

\subsection{Experimental Setup}
\label{sec:exp-setup}

\paragraph{Benchmarks and Observations.}
We evaluate our model on DexJoCo~\cite{wang2026dexjoco}, and we use the bimanual task subset under rand-obj, with an embodiment of a dual-arm Franka Panda paired with two Allegro Hands.

The evaluation is restricted to bimanual data to maintain compatibility with the pretrained egocentric-view visual prediction setup.
The selected tasks are Microwave cook, Hanoi, Assembly, Photograph, and Unlock iPad.
We use all 100 episodes to train a single-task policy for each task.
Geometry supervision is obtained from the simulation environment when replaying the training episodes. 

\paragraph{Training and Evaluation Protocol.}
For training, we follow the DexJoCo protocol, and the reference fine-tuning recipe is summarized in Table~\ref{tab:training-config}. We build the method upon the LaWAM implementation~\cite{chen2026lawam} with the joint interaction encoder described in Sec.~\ref{sec:joint-representation}.

For auxiliary loss weighting, we set $\lambda_{\mathrm{vis}}=\lambda_{\mathrm{lat}}=\lambda_{\mathrm{geo}}=0.1$.
Predicted future features remain differentiable through the interaction branch, while the original dense-future conditioning path retains stop-gradient.
The training is run on 4 NVIDIA A800 40GB GPUs with a global batch size of 32.

For evaluation, we report task success rate under each environment's success criterion. For task $k$, we conduct 50 independent rollout trials.
Each policy is evaluated over 8 different seeds, and the resulting mean and standard deviation are reported as the final success rate for each task.
The policy executes the first 8 actions of the predicted chunks before receiving a new observation.

\begin{table}[t]
\centering
\small
\setlength{\tabcolsep}{3pt}
\caption{Training configuration in DexJoCo.}
\label{tab:training-config}
\begin{tabular}{@{}lc@{}}
\toprule
Setting & DexJoCo \\
\midrule
Updates / global batch & 40,000 / 32 \\
Warmup updates & 1,000 \\
Action horizon $H$ & 30 \\
Data/control rate & 30 Hz \\
Future offset $\Delta$ & 29 frames \\
World-model image size & $256\!\times\!256$ \\
Flow integration steps & 10 \\
\bottomrule
\end{tabular}
\end{table}

\subsection{Main Results}
\label{sec:exp-main}
\begin{figure*}[t]
  \centering
  \includegraphics[width=\textwidth]{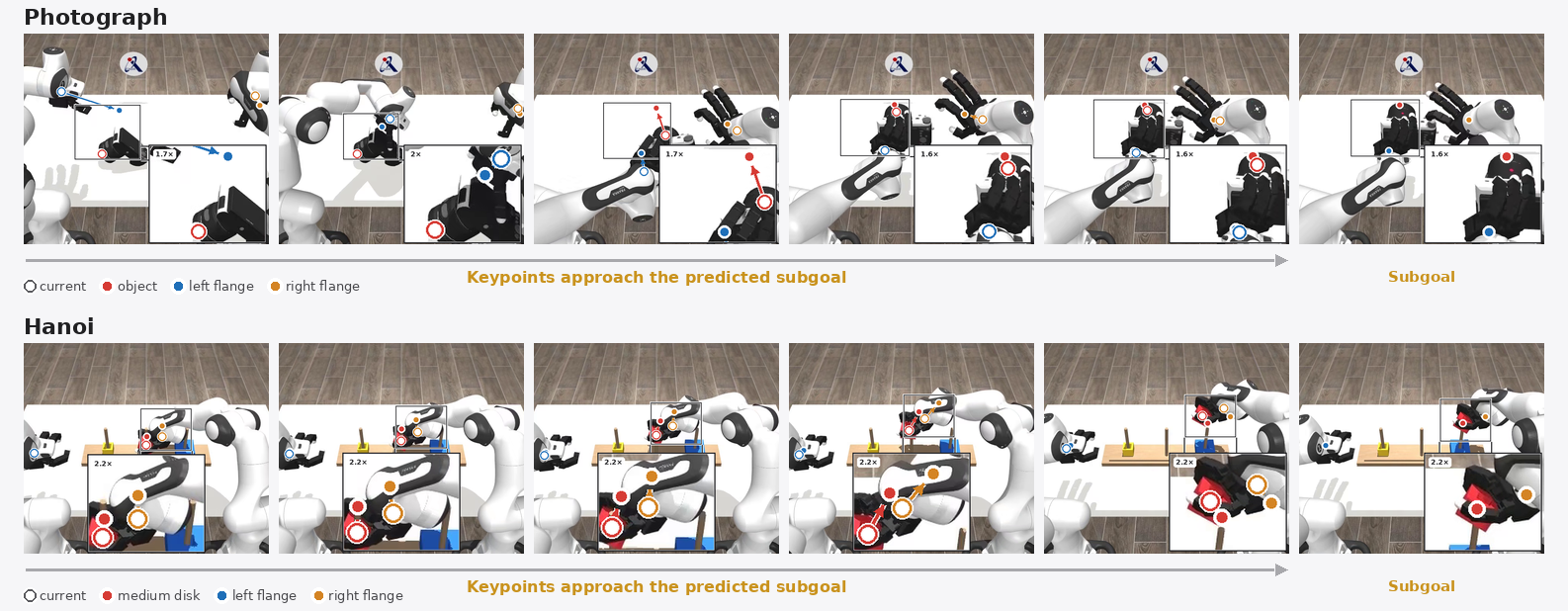}
  \caption{\textbf{Subgoal-guided action generation with object-hand geometry awareness.}
    Each row visualizes the readout from the geometry prediction heads at inference time, where hollow circles stand for the current position and solid circles stand for the targeted position. 
    The direction of arrows indicates how flanges and objects are supposed to move.}
  \label{fig:fig-exp-visualized}
\end{figure*}

\begin{table}[t]
\centering
\footnotesize
\setlength{\tabcolsep}{2.5pt}
\caption{DexJoCo bimanual task success rates (\%). Entries are mean $\pm$ standard deviation.}
\label{tab:dexjoco-results}
\begin{tabular}{@{}lcccc@{}}
\toprule
Task & \shortstack{GR00T\\N1.5} & $\pi_{0.5}$ & LaWAM & Ours \\
\midrule
Hanoi & 0.7 $\pm$ 1.2 & 15.3 $\pm$ 3.1 & 30.5 $\pm$ 6.7 & 38.3 $\pm$ 8.4 \\
Microwave & 50.7 $\pm$ 4.6 & 70.0 $\pm$ 3.5 & 64.8 $\pm$ 5.3 & 82.0 $\pm$ 4.9 \\
Photograph & 40.7 $\pm$ 7.0 & 56.7 $\pm$ 5.0 & 55.0 $\pm$ 7.9 & 70.3 $\pm$ 6.7 \\
Assembly & 0.7 $\pm$ 1.2 & 5.3 $\pm$ 1.2 & 8.0 $\pm$ 3.2 & 7.5 $\pm$ 2.3 \\
Unlock iPad & 12.7 $\pm$ 11.0 & 12.0 $\pm$ 3.5 & 13.8 $\pm$ 4.3 & 15.3 $\pm$ 5.3 \\
\midrule
Task Average & 21.1 & 31.9 & 34.4 & 42.7 \\
\bottomrule
\end{tabular}
\end{table}
We compare against LaWAM~\cite{chen2026lawam}, $\pi_{0.5}$~\cite{intelligence2025pi}, and NVIDIA Isaac GR00T.
Table~\ref{tab:dexjoco-results} reports per-task and task-average success rates under the rand-obj split. DexLaWAM achieves the highest task-average success rate, reaching 42.7$\%$. Our method shows steady performance gain compared with 21.1$\%$ for GR00T-N1.5, 31.9$\%$ for $\pi_{0.5}$, and 34.4$\%$ for LaWAM.
The largest task performance gain comes from Microwave cook, Photograph, and Hanoi, where our method exceeds LaWAM by 17.2$\%$, 15.3$\%$, and 7.8$\%$, respectively. 
On Assembly and Unlock iPad, the performance gain compared to LaWAM is relatively marginal, which is mainly attributed to the fact that these tasks require extremely precise object modeling strategies to guarantee success of such interaction, which is also partially manifested by the success rate of baseline VLA models.

\subsection{Ablation Studies}
\label{sec:exp-ablation}

We organize the ablation study mainly around three design choices: First, could the geometry supervision for the compact visual tokens be removed? Second, is this explicit visual-token injection path really indispensable? Third, given the fact that additionally injected visual tokens inherit knowledge from world model prediction, is the original dense world-model feature conditioning path still necessary?
For component ablation studies, the evaluation protocols for each task also remain the same as in the main experiments. 

\begin{table}[t]
\centering
\footnotesize
\setlength{\tabcolsep}{3pt}
\caption{Ablation success rates (\%) under rand-obj for all five bimanual tasks on DexJoCo.}
\label{tab:ablation-results}
\begin{tabular}{@{}lcccc@{}}
\toprule
Variant & Full Method & \shortstack{w/o geometry\\supervision} & \shortstack{w/o visual\\token injection} & \shortstack{w/o feats\\from WM} \\
\midrule
Hanoi & 38.3 $\pm$ 8.4 & 28.8 $\pm$ 4.5 & 33.8 $\pm$ 6.7 & 22.3 $\pm$ 3.9 \\
Photograph & 70.3 $\pm$ 6.7 & 68.3 $\pm$ 8.2 & 59.5$\pm$ 8.7 & 62.0 $\pm$ 8.7 \\
Assembly & 7.5 $\pm$ 2.3 & 11.5 $\pm$ 4.0 & 9.0 $\pm$ 5.1 & 5.5 $\pm$ 3.1 \\
Unlock iPad & 15.3 $\pm$ 5.3 & 15.0 $\pm$ 6.2 & 16.3 $\pm$ 5.2 & 19.3 $\pm$ 4.9 \\
Microwave & 82.0 $\pm$ 4.9 & 73.3 $\pm$ 6.4 & 61.8 $\pm$ 5.5 & 69.5 $\pm$ 4.9 \\
\midrule
Task Average & 42.7 & 39.4 & 36.1 & 35.7 \\
\bottomrule
\end{tabular}
\end{table}

\paragraph{Geometry Supervision.}
To examine whether this geometry supervision design contributes to downstream performance, we retain the generation of joint visual tokens $r_t$ and their cross-attention injection into the action expert, but set $\lambda_{\mathrm{geo}}=0$.
The latent-prediction objectives and original dense conditioning remain unchanged, and action-loss gradients could still be back-propagated to the compact tokens via the injection path.
The removal of geometry supervision yields significant degradation over Hanoi and Microwave cook. When it comes to overall task-average performance, the presence of this geometry loss at training time indeed shows certain performance gain on downstream tasks. Besides, as shown in Figure~\ref{fig:fig-exp-visualized}, the existence of geometry supervision also offers a convenient tool for visualizing the geometry subgoals for hand and objects.

\paragraph{Visual Token Injection.}
In this ablation, we aim to figure out whether this direct injection of generated visual compact tokens to the action expert is necessary. We retain the joint visual-token encoder, future-geometry readout, and auxiliary geometry loss; only the direct action-loss path through the compact tokens is absent.
The absence of visual token injection reduces the task-average success rate and performance over most tasks, with the task-average success rate dropping from 42.7$\%$ to 36.1$\%$. 
This result shows that the direct injection of geometry-aware visual tokens indeed introduces a steady improvement for better task completion.

\paragraph{Dense Feature Injection from Latent World Model.}
We verify the contribution of the inherited concatenated DINO features by removing the direct current/future DINO inputs to the action expert.
In this experiment, the world model continues to predict future features for the joint compact encoder, and visual-token generation, future-geometry supervision, and cross-attention injection remain enabled.
The action expert therefore receives visual context through the VLM and compact-token pathways while retaining robot-state conditioning.
The removal of original dense DINO feature injection manifests a performance degradation over most of the tasks and negatively influences task average performance, reducing the overall success rate from 42.7$\%$ to 35.7$\%$.
The result shows that subgoal conditioning for action generation is still indispensable, and that geometry awareness alone does not fully explain the performance improvement.

\subsection{Robustness Experiment}
\label{sec:exp-realrobot}
Ground truth geometry supervision is usually presented in the form of pseudo labels via pose estimation tools in real-world settings. 
To verify the potential of our method in real-world robot settings, we implement a pose estimation pipeline and evaluate the result of training DexLaWAM with geometry supervision constructed out of estimated object poses. 

Our pipeline works as follows: we first apply SAM3~\cite{carion2026sam} to an egocentric view video to segment desired object masks; then we generate validation masks for frames based on the presence score reported by SAM3; the extracted masks would then be provided to FoundationPose~\cite{wen2024foundationpose} together with RGB-D information and corresponding CAD models to generate predicted pose labels for each entity; finally, we rectify the object pose and align its estimated coordinates with the robot's base coordinates.

\begin{table}[t]
\centering
\footnotesize
\setlength{\tabcolsep}{2.5pt}
\caption{DexJoCo bimanual task success rates (\%) using estimated object pose and ground truth object pose in a simulation environment. GT stands for ground truth object pose, and FP stands for object pose estimated by FoundationPose.}
\label{tab:fp-results}
\begin{tabular}{@{}lcc@{}}
\toprule
Task & GT & FP \\
\midrule
Hanoi & 38.3 $\pm$ 8.4 & 25.0 $\pm$ 3.5 \\
Microwave & 82.0 $\pm$ 4.9 & 81.0 $\pm$ 3.8 \\
Photograph & 70.3 $\pm$ 6.7 &  60.8 $\pm$ 3.5 \\
Assembly & 7.5 $\pm$ 2.3 & 4.3 $\pm$ 2.7 \\
Unlock iPad & 15.3 $\pm$ 5.3 & 13.3 $\pm$ 5.0 \\
\midrule
Task Average & 42.7 & 36.9 \\
\bottomrule
\end{tabular}
\end{table}
We process the dataset in DexJoCo and re-train DexLaWAM with estimated object pose using the same recipe. 
The resulting performance on DexJoCo is shown in Table~\ref{tab:fp-results}.
The model re-trained on estimated poses yields stable performance over the majority of tasks, and maintains the performance advantage over the baseline models.

\section{Conclusion}
\label{sec:conclusion}

We propose DexLaWAM, a latent world action model grounded in the geometry of a future hand-object interaction.
From the current observation and language instruction, the model predicts future visual features, compresses the current and predicted features into compact tokens, and trains those tokens to recover future object pose, articulation, and displacements to both hands.
On five simulated bimanual DexJoCo tasks under rand-obj, DexLaWAM consistently outperforms conventional VLA models represented by $\pi_{0.5}$ and GR00T-N1.5 as well as the latent world action model represented by LaWAM. 
Training with object pose provided by visual foundation models also demonstrates improved performance compared with baseline models, showing a promising feasibility of real-robot deployment.

Meanwhile, we also notice that the performance improvement remains relatively small for precision-oriented tasks like Unlock iPad and Assembly. These results suggest that while the current method has already improved the performance via injected hand-object geometry awareness, there's still room for improving performance on precise manipulations in future work.


\bibliographystyle{unsrtnat}
\bibliography{references}

\appendix
\clearpage
\setcounter{page}{1}

\section{Additional Results on DexArena}
\label{sec:exp-extensive}

\paragraph{Benchmark.}
The main paper evaluates DexLaWAM on five bimanual DexJoCo~\cite{wang2026dexjoco} tasks with Franka Panda arms and Allegro hands.
To test the method on a different hand and simulator, we also run it on DexArena~\cite{ping2026dexarena}, a dexterous manipulation benchmark built on SAPIEN~\cite{Xiang_2020_SAPIEN} and ManiSkill~\cite{taomaniskill3}.
We use its 30 stage-level tasks with the Franka Panda and Sharpa hand embodiment, and evaluate each stage on its own.
Among the 30 tasks, Open Package is bimanual, and the rest of them use a single arm.
All policies are fine-tuned on provided DexArena demonstrations.

\paragraph{Training.}
We train one policy per task with the recipe of the main paper: 40,000 updates and a global batch size of 32.
DexArena demonstrations are recorded at 20 Hz, so the action horizon $H=30$ covers 1.5 s and the future-feature offset $\Delta=29$ corresponds to 1.45 s.
The interaction encoder and the loss weights are unchanged.
On single-arm tasks, the object-to-hand displacement of the unused arm is undefined and is masked in the geometry loss.
As in the main paper, geometry labels are used only during training. At test time, the policy receives RGB images, the robot state, and the language instruction.

\paragraph{Evaluation.}
We compare with GR00T-N1.7~\cite{nvidia_groot_n15}, $\pi_{0.5}$~\cite{intelligence2025pi}, and LaWAM~\cite{chen2026lawam}.
LaWAM is fine-tuned by us with the same recipe as DexLaWAM.
The GR00T-N1.7 and $\pi_{0.5}$ numbers are copied from the DexArena paper~\cite{ping2026dexarena}, where $\pi_{0.5}$ is fine-tuned with LoRA. We did not rerun these two baselines, and they keep the reset seeds and inference settings of that paper.
We report the success rate under each environment's success criterion and the unweighted mean over the 30 tasks.
LaWAM and DexLaWAM are evaluated for 50 episodes per task with reset seeds 0--49.
LaWAM executes the first 15 actions of each predicted 30-action chunk before replanning, whereas DexLaWAM executes 8, 15, or 30 actions depending on the task.
Each entry is a single run of 50 episodes, so one episode corresponds to 2 points.

\begin{table}[t]
\centering
\footnotesize
\setlength{\tabcolsep}{2.5pt}
\caption{DexArena stage-level task success rates (\%) over 50 evaluation episodes per task. GR00T-N1.7 and $\pi_{0.5}$ results are taken from the DexArena paper~\cite{ping2026dexarena}.}
\label{tab:dexarena-results}
\begin{tabular}{@{}lcccc@{}}
\toprule
Task & LaWAM & \shortstack{GR00T\\N1.7}  & $\pi_{0.5}$ & \shortstack{DexLaWAM\\(Ours)} \\
\midrule
Scoop Tomato    & 14 & 12 & 32 & 40 \\
Unscrew Cap     & 50 & 62 & 46 & 64 \\
Insert Plug     & 10 & 6  & 12 & 20 \\
Pick Bolt       & 18 & 44 & 12 & 18 \\
Seat Nut        & 20 & 26 & 2 & 18 \\
Type Keys       & 0 & 32 & 0 & 0 \\
Lay Flat Panel  & 34 & 64 & 0 & 48 \\
Insert Rail     & 24 & 16 & 8 & 46 \\
Aspirate Liquid & 48 & 8  & 26 & 40 \\
Dispense Liquid & 12 & 8  & 0 & 6 \\
Apple to Blender& 62 & 54 & 38 & 68 \\
Place Lid       & 24 & 42 & 16 & 28 \\
Press Button    & 76 & 64 & 68 & 68 \\
Open Package    & 94 & 64 & 58 & 90 \\
Pick Debris     & 2 & 0  & 0 & 4 \\
Place Bread     & 56 & 60 & 70 & 78 \\
Pick Bottle     & 60 & 78 & 54 & 36 \\
Pour Beads     & 92 & 78 & 52 & 100 \\
Pick Charger    & 90 & 78 & 78 & 94 \\
Dump Dustpan    & 72 & 82 & 78 & 74 \\
Open Cabinet    & 100 & 92 & 98 & 100 \\
Open Drawer     & 100 & 98 & 98 & 98 \\
Fasten Screw    & 100 & 84 & 94 & 100 \\
Open Fridge     & 100 & 94 & 96 & 98 \\
Close Fridge    & 100 & 98 & 100 & 100 \\
Open Lunchbox   & 100 & 100 & 100 & 100 \\
Turn Nut        & 100 & 100 & 100 & 100 \\
Click Mouse     & 100 & 98 & 62 & 88 \\
Open Laptop     & 100 & 100 & 82 & 96 \\
Extract Apple   & 58 & 100 & 82 & 80 \\
\midrule
Task Average    & 60.5 & 61.4 & 52.1 & 63.3 \\
\bottomrule
\end{tabular}
\end{table}

\paragraph{Results.}
Table~\ref{tab:dexarena-results} lists the per-task success rates.
DexLaWAM has the highest average at 63.3\%, followed by GR00T-N1.7 (61.4\%), LaWAM (60.5\%), and $\pi_{0.5}$ (52.1\%).
The 2.8-point gain over LaWAM is smaller than the gain on DexJoCo in the main paper.
One reason is that LaWAM already reaches 100\% on nine of the 30 tasks. On the other 21 tasks the average rises from 43.6\% to 48.6\%.

The largest gains over LaWAM are on Scoop Tomato (14\% to 40\%), Insert Rail (24\% to 46\%), Place Bread (56\% to 78\%), and Extract Apple (58\% to 80\%).
Unscrew Cap and Lay Flat Panel each gain 14 points, and Insert Plug gains 10.
These are tool-use, placement, and insertion tasks, where success depends on bringing an object to a target pose relative to the hand or to another object. This is the kind of interaction that the geometry supervision is designed for.

DexLaWAM is better than LaWAM on 13 tasks, equal on seven, and worse on ten.
The largest drops are on Pick Bottle (60\% to 36\%) and Click Mouse (100\% to 88\%).
Type Keys, Pick Debris, and Dispense Liquid stay at or below 12\% for both methods.
With 50 episodes per task, a gap of a few points on a single task is within evaluation noise, so we rely on the average and on the larger per-task differences.

\section{Multi-task Results on DexJoCo}
\label{sec:exp-multitask}
The main paper trains a separate policy for each DexJoCo task.
Here we train one policy on all five bimanual rand-obj tasks (Hanoi, Microwave, Photograph, Assembly, and Unlock iPad) and evaluate it on the same five tasks.

LaWAM and DexLaWAM use the same five-task data mixture, initialization, and optimization settings.
Since one model now has to cover five tasks, we raise the training budget from 40,000 to 60,000 updates, the budget that DexJoCo uses for post-training $\pi_{0.5}$, and keep the global batch size at 32.
All other hyperparameters follow the main paper.

We evaluate LaWAM and DexLaWAM with three seeds (0--2) and 50 rollouts per task and seed, the same number of seeds and rollouts as in DexJoCo.
The policy executes the first 16 actions of each predicted chunk before replanning.
Table~\ref{tab:dexjoco-multitask-results} reports the mean and sample standard deviation of the three per-seed success rates. The last row is the unweighted mean over the five tasks.
The DP-T~\cite{chi2023diffusionpolicy} and $\pi_{0.5}$ numbers are copied from the DexJoCo paper~\cite{wang2026dexjoco}.
Those policies are trained jointly on all 11 DexJoCo tasks and deployed with asynchronous inference and temporal ensembling, so we list them as a reference. The matched comparison is between LaWAM and DexLaWAM.

\begin{table}[t]
\centering
\footnotesize
\setlength{\tabcolsep}{2.5pt}
\caption{DexJoCo bimanual task success rates (\%) under rand-obj with multi-task training. Entries are mean $\pm$ standard deviation over three evaluation seeds. DP-T and $\pi_{0.5}$ results are taken from the DexJoCo paper~\cite{wang2026dexjoco}.}
\label{tab:dexjoco-multitask-results}
\begin{tabular}{@{}lcccc@{}}
\toprule
Task        & DP-T              & $\pi_{0.5}$     & LaWAM             & DexLaWAM \\
\midrule
Hanoi       & $8.0\pm2.0$       & $4.7\pm3.1$       & $22.0\pm3.5$      & $38.7\pm6.4$ \\
Microwave   & $42.7\pm6.4$      & $34.7\pm13.6$     & $74.0\pm3.5$      & $88.0\pm6.9$ \\
Photograph  & $28.0\pm6.0$      & $7.3\pm5.0$       & $53.3\pm8.1$      & $50.0\pm6.0$ \\
Assembly    & $1.3\pm2.3$       & $4.0\pm5.3$       & $2.7\pm3.1$       & $6.0\pm2.0$ \\
Unlock iPad & $0.0\pm0.0$       & $0.0\pm0.0$       & $0.7\pm1.2$       & $5.3\pm1.2$ \\
\midrule
Task Average & 16.0             & 10.1              & 30.5              & 37.6 \\
\bottomrule
\end{tabular}
\end{table}

DexLaWAM reaches 37.6\% on average, 7.1 points above LaWAM (30.5\%).
It is better on four of the five tasks: Hanoi (22.0\% to 38.7\%), Microwave (74.0\% to 88.0\%), Assembly (2.7\% to 6.0\%), and Unlock iPad (0.7\% to 5.3\%).
On Photograph, it is 3.3 points lower (50.0\% versus 53.3\%), which is within one standard deviation of either method.
Assembly and Unlock iPad stay below 10\% for both methods, so peg insertion and keypad entry remain largely unsolved when one policy has to cover all five tasks.
For reference, DP-T and $\pi_{0.5}$ average 16.0\% and 10.1\% in the DexJoCo paper.

\end{document}